\documentclass[sigconf]{acmart}

\copyrightyear{2027}
\acmYear{2027}
\setcopyright{cc}
\setcctype{by}
\acmConference[KDD '27]{Proceedings of the 33rd ACM SIGKDD Conference on Knowledge Discovery and Data Mining V.1}{August 01--05, 2027}{San Jose, CA, USA}
\acmBooktitle{Proceedings of the 33rd ACM SIGKDD Conference on Knowledge Discovery and Data Mining V.1 (KDD '27), August 01--05, 2027, San Jose, CA, USA}
\acmDOI{10.1145/3862868.3871265}
\acmISBN{979-8-4007-3134-1/2027/08}
\usepackage{booktabs}
\usepackage{balance}
\theoremstyle{definition}
\newtheorem{remark}{Remark}
\AtBeginDocument{\theoremstyle{acmplain}\newtheorem{fact}[theorem]{Fact}}

\begin{document}

\title{When Is Interaction Order Identifiable?}

\author{Valentina V. Kuskova}
\orcid{0000-0003-4716-2544}
\affiliation{%
  \institution{Lucy Family Institute for Data \& Society  \\University of Notre Dame}
  \city{Notre Dame}
  \state{Indiana}
  \country{USA}}
\email{vkuskova@nd.edu}

\author{Dmitry Zaytsev}
\orcid{0000-0002-0902-3896}
\affiliation{%
  \institution{Lucy Family Institute for Data \& Society  \\ University of Notre Dame}
  \city{Notre Dame}
  \state{Indiana}
  \country{USA}}
\email{zaytsevdi2@gmail.com}

\author{Michael Coppedge}
\orcid{0000-0002-4865-6901}
\affiliation{%
  \institution{Department of Political Science  \\University of Notre Dame}
  \city{Notre Dame}
  \state{Indiana}
  \country{USA}}
\email{mcoppedg@nd.edu}

\renewcommand{\shortauthors}{Valentina V. Kuskova, Dmitry Zaytsev, and Michael Coppedge}

\begin{abstract}
Modern data-mining methods increasingly discover higher-order
interactions, yet whether the \emph{order} of a discovered
interaction -- two-way, three-way, or higher -- is actually determined by the data remains an open identifiability question. Existing theory resolves this question only under idealized independence assumptions, whereas real predictors are almost always correlated. We formalize interaction order through the projection geometry of bounded-order function spaces and characterize its identifiability under correlated Gaussian predictors. For a canonical third-order interaction whose predictors have correlation $\rho$, we derive an exact degradation law: the fraction of the interaction's variance that remains identifiable as third-order equals $(1-\rho^2)^2/\bigl((1+\rho^2)(1+2\rho^2)\bigr)$. The law shows that identifiable third-order structure degrades smoothly, vanishes quadratically with support deficiency, and collapses only under exact functional dependence. We extend this law in closed form to a family of three-way targets indexed by their Hermite spectrum. Beyond this quantitative characterization, we prove that interaction order remains identifiable throughout the entire nondegenerate regime ($\rho<1$), despite the failure of both known sufficient conditions for interaction decomposition under dependence: the density lower-bound condition fails for every $\rho\neq0$, while the recently proposed subspace-angle criterion fails for all $\rho\ge1/2$.
Experiments closely match the predicted degradation law across random seeds, accurately predict the degradation curve of a non-polynomial target out of sample, and reveal a practical diagnostic for interaction discovery: insufficiently expressive function classes systematically overestimate interaction order, whereas neural interaction detectors remain largely invariant to predictor correlation. These results show that reliable interaction discovery under dependence requires agreement across sufficiently expressive function classes rather than reliance on any single interaction detector.
\end{abstract}




\maketitle

% ======================================================================
% Paper A -- Introduction
% Structure: problem -> closed-form law ->
% validation -> counterexample as the twist -> positioning.
% Hooker/Chastaing/Idrissi cited lightly here; discussed in Sec. 2.
% ======================================================================

\section{Introduction}
\label{sec:intro}

Modern machine learning methods increasingly discover higher-order interactions in high-dimensional data. Hierarchical interaction selection~\cite{bien2013}, neural interaction detection~\cite{tsang2018}, attention-based architectures, and generalized additive models with interactions \cite{lou2013,lengerich2020} all seek combinations of variables whose joint effect cannot be explained by lower-order terms alone. In many applications, the reported \emph{order} of an interaction, whether it is pairwise, three-way, or higher, is itself an important scientific conclusion, guiding model interpretation, feature engineering, and downstream decision making.

A fundamental question therefore remains unanswered: \emph{when is a reported interaction order actually identifiable from the data?} Existing interaction-learning methods implicitly assume that higher-order interactions can be distinguished from lower-order ones, yet real datasets almost always contain correlated predictors. Under dependence, part of an apparent higher-order interaction may become explainable by lower-order structure induced by the input distribution itself. Consequently, a detector may correctly identify a nonlinear dependence while overstating the interaction order supported by the data. The practical problem is therefore not whether predictor dependence exists, but how dependence changes the amount of interaction order that remains identifiable.

This paper develops a quantitative theory of interaction-order identifiability under correlated predictors. We formalize interaction order through the projection geometry of bounded-order function spaces and analyze this geometry in the canonical Gaussian dependence model. For a canonical third-order interaction with predictor correlation $\rho$, we derive an exact degradation law for the fraction of irreducible third-order structure that survives,
\begin{equation}
  F_2(\rho) \;=\; \frac{(1-\rho^2)^2}{(1+\rho^2)(1+2\rho^2)} .
\end{equation}
Rather than showing only that dependence makes interaction recovery more difficult, this law precisely quantifies the degradation. Identifiable third-order structure decreases smoothly as predictor correlation increases, vanishes quadratically with the support deficiency $1-\rho^2$, and collapses only under exact functional dependence ($\rho=1$), where a genuinely three-way mechanism becomes observationally indistinguishable from a two-way one. We further extend the analysis in closed form to a family of genuinely three-way targets indexed by their Hermite spectrum.

Our theoretical analysis yields two complementary insights. First, interaction order remains identifiable throughout the entire nondegenerate Gaussian regime ($\rho<1$), despite increasing predictor dependence. Second, this identifiability persists even though both currently known sufficient conditions for interaction decompositions under dependence fail. Correlated Gaussian inputs violate the classical density lower-bound condition ~\cite{hooker2007,chastaing2012} for every $\rho\neq0$, while the recently proposed subspace-angle condition fails for all $\rho\ge1/2$ in the minimal three-variable geometry. These results separate two questions that have previously been treated together: constructing complete interaction decompositions and determining interaction order. The former requires substantially stronger conditions than the latter.

The theory also has direct implications for interaction learning in practice. Interaction discovery is an established data-mining problem~\cite{lou2013,bien2013,tsang2018}, and its detectors are routinely applied to correlated features. Our result tells a practitioner when the order such a detector reports can be trusted and when dependence has made that order unidentifiable, and the cross-class agreement check developed below is a procedure a practitioner can apply directly. Extensive experiments closely follow the predicted degradation law across the full range of correlations and accurately predict the degradation of non-polynomial targets out of sample. More importantly, they reveal a practical diagnostic for evaluating interaction detectors. Insufficiently expressive function classes systematically overestimate interaction order because unrecoverable higher-order structure is absorbed into lower-order approximations. In the same vein, a widely used neural interaction detector ~\cite{tsang2018}  reports nearly constant three-way interaction strength across the entire correlation range, including regimes where the identifiable third-order component has effectively vanished. The detector is internally consistent—it measures weight-space interaction strength—but its reported order is insensitive to the identifiability imposed by the data distribution. Together, these results suggest that reliable interaction discovery under dependence should be validated through agreement across sufficiently expressive function classes rather than by any single interaction detector.

Existing theory asks when complete interaction decompositions exist under dependence; we instead ask how much interaction order remains identifiable when dependence is unavoidable. Our contributions are summarized as follows.

\begin{itemize}
\item We formalize interaction order as a property of the projection geometry of bounded-order function spaces, requiring only a top-level projection split rather than a complete interaction decomposition (Section~\ref{sec:order-theory}).
\item We prove that interaction order remains identifiable throughout the nondegenerate Gaussian regime and derive an exact degradation law governing the loss of identifiable third-order structure, together with a closed-form extension to a family of Hermite-spectrum targets (Theorems~\ref{thm:gaussian-order} and~\ref{thm:F}).
\item We show that both existing sufficient conditions for interaction decompositions fail throughout substantial portions of this regime, demonstrating that interaction-order identifiability requires substantially weaker conditions than complete decomposition (Lemma~\ref{lem:c2fails}, Proposition~\ref{prop:a2}).
\item We derive practical estimation consequences, showing that insufficiently expressive function classes systematically inflate apparent interaction order and providing a principled diagnostic for interpreting interaction discoveries under predictor dependence (Section~\ref{sec:estimation}).
\item We validate the theory experimentally, showing close agreement with the predicted degradation law and demonstrating that agreement across expressive function classes provides a more reliable indicator of interaction order than any individual interaction detector(Section~\ref{sec:exp-detectors}).
\end{itemize}

% ======================================================================
% Paper A -- Section: When Is Interaction Order Identifiable?
% FULL DRAFT with proofs. Fleshed from paperA_theorem_skeleton.tex.
% Conventions: probabilists' Hermite He_n, E[He_n^2] = n!; normalized
% \hat{he}_n = He_n/\sqrt{n!}. All numerical values cited from artifacts
% in MyDrive/KDD_Interactions/results/<experiment>/.
% Scope rules S1-S3 as in the skeleton remain in force.
% ======================================================================

\section{When Is Interaction Order Identifiable?}
\label{sec:order-theory}

Before the formal development, we state in plain terms what the section establishes. A function of three inputs has interaction order three if no sum of functions of at most two inputs reproduces it, and the irreducible third-order fraction is the share of its variance that such sums cannot reach. When the inputs are independent, a product like $X_1X_2X_3$ is entirely third-order: every two-variable function is orthogonal to it. When two of the inputs are correlated, two-variable functions gain a new ability. A function of $X_1$ and $X_2$ can now imitate part of a function of $X_3$ and $X_2$, because $X_3$ carries information about $X_1$, so a sum of two-variable functions can absorb part of the three-way product. The absorbed share grows with the correlation, and at perfect correlation $X_3$ is a copy of $X_1$ and the product becomes a two-variable function outright. Two questions follow: whether the best two-variable approximation is well defined at all under dependence (Theorem~\ref{thm:gaussian-order}), and how much of the three-way structure it absorbs (Theorem~\ref{thm:F}). A reader who wants only the results can skip to Section~\ref{sec:estimation}.

We first introduce the function spaces that define interaction order, then review the two existing theoretical frameworks for identifiability under dependence before presenting our Gaussian analysis. Let $X = (X_1,\dots,X_d)$ be a random input vector and let $h(X)$ be the target function. For $A \subseteq \{1,\dots,d\}$, let $\sigma_A$ denote the
$\sigma$-algebra generated by $X_A$, and write
$H_A=L^2(\sigma_A)$ for the corresponding Hilbert space of
square-integrable functions of $X_A$.

\subsection{Function Spaces and Interaction Order}

\begin{definition}[$k$-th order function space]
\label{def:Sk}
For $k \in \{0,\dots,d\}$, let $\mathcal{S}_k$ be the $L^2$-closure of
$\sum_{|A| \le k} H_A$: functions that can be approximated arbitrarily well in
$L^2$ by sums of functions, each depending on at most
$k$ inputs.
\end{definition}

\begin{definition}[Interaction order; irreducible fraction]
\label{def:order}
The \emph{interaction order} of $h$ is is the smallest
integer $k$ such that
$\operatorname{ord}(h) = \min\{k : \operatorname{dist}(h,\mathcal{S}_k) = 0\}$,
and the \emph{irreducible $(k{+}1)$-order fraction} is
$F_{k}(h) = \operatorname{dist}(h,\mathcal{S}_k)^2 / \operatorname{Var}(h)$.
\end{definition}

\begin{remark}[Interaction order requires only the top-level projection]
\label{rem:toplevel}
The quantities $\operatorname{ord}(h)$ and $F_k(h)$ are well defined whenever
$\mathcal{S}_k$ is closed, since the distance to a closed subspace is attained
by a unique orthogonal projection; no decomposition of
$\mathcal{S}_k$ into interaction components is required. Identifying
the interaction \emph{order} is therefore strictly weaker than identifying 
all interaction \emph{components}.
\end{remark}

\subsection{Identifiability Under Bounded Relative Density}

Existing theory establishes interaction-order identifiability under assumptions that guarantee a complete hierarchically orthogonal decomposition. Chastaing, Gamboa, and Prieur~\cite{chastaing2012} establish existence
and uniqueness of the hierarchically orthogonal decomposition under two
assumptions. First, \textnormal{(C.1)} requires that the joint distribution $P_X \ll \nu$ be absolutely continuous with respect to a product measure $\nu$. Second, 
\textnormal{(C.2)} requires the existence of a constant $0 < M \le 1$ such that
$p_X \ge M\, p_{X_u}\, p_{X_{u^c}}$ $\nu$-a.e.\ for every subset $u$.
Hooker~\cite{hooker2007} proved the corresponding result for Lebesgue measure, making it an
important precursor of the more general framework.

\begin{fact}[Order identifiability under bounded relative density
(Chastaing et al.~\cite{chastaing2012}, Thm.~1)]
\label{thm:regime1}
Under \textnormal{(C.1)}--\textnormal{(C.2)}, the hierarchically
orthogonal decomposition of $h$ exists and is unique, every
$\mathcal{S}_k$ is closed, and $\operatorname{ord}(h)$ equals the largest
$|A|$ with a nonzero component. Thus interaction order is identified
from the observational distribution.
\end{fact}

\begin{lemma}[\textnormal{(C.2)} fails for correlated Gaussian inputs]
\label{lem:c2fails}
Let $(X_1,X_3)$ be standard bivariate Gaussian with correlation
$\rho \neq 0$. Then the Gaussian copula density is not bounded below,
so \textnormal{(C.2)} fails.
\end{lemma}

\begin{proof}
For $p=2$, \textnormal{(C.2)} is equivalent to the copula density being
bounded below by $M$~\cite[Prop.~4]{chastaing2012}. In Gaussian
coordinates,
$\log c(x,y) = \bigl(2\rho xy - \rho^2 x^2 - \rho^2 y^2\bigr) /
\bigl(2(1-\rho^2)\bigr) - \tfrac{1}{2}\log(1-\rho^2)$.
For $\rho > 0$, along $(x,y) = (-t,t)$ this equals
$-\rho t^2/(1-\rho) - \tfrac{1}{2}\log(1-\rho^2) \to -\infty$ as
$t \to \infty$; for $\rho < 0$ take $(t,t)$. Hence
$\inf c = 0$, so no $M > 0$ exists.
\end{proof}

Fact~\ref{thm:regime1} therefore does not apply to jointly Gaussian
inputs, the canonical dependence model for time series.

\subsection{Existing Theory Under Mild Dependence}

Idrissi et al.~\cite{idrissi2025} prove existence and uniqueness of the orthocanonical Hoeffding decomposition under two
\emph{sufficient} conditions: \textnormal{(A1)} non-perfect functional dependence
($\sigma_A \cap \sigma_B = \sigma_{A \cap B}$ for all $A,B$; here stated in its
$L^2$ form $H_A \cap H_B = H_{A\cap B}$), and \textnormal{(A2)}
non-degenerate stochastic dependence: the \emph{Feshchenko matrix}
$\Delta$, indexed by the power set, with $\Delta(A,A) = 1$ and
$\Delta(A,B) = -c(H_A,H_B)$ for $A \neq B$, is positive definite. Here
$c(\cdot,\cdot)$ is the Friedrichs angle: the cosine of the minimal
angle between subspaces after removing their intersection; nested
pairs have $c = 0$ by definition. Both conditions are sufficient for
the decomposition but are not claimed necessary. The results below
separate \textnormal{(A2)} from interaction-order identifiability.

Throughout the remainder of this section we work in the following
\emph{probe setting}: $d = 3$; $X_1, X_2, X_3$ standard Gaussian;
$X_2$ independent of $(X_1, X_3)$; $\operatorname{corr}(X_1,X_3) = \rho
\in [0,1]$ (the sign is immaterial by symmetry). This is the minimal
setting in which a genuinely three-way target meets a single axis of
dependence.

\begin{lemma}[A1 holds iff there is no rank collapse]
\label{lem:a1}
In the probe geometry with $\rho < 1$, the $L^2$ form of
\textnormal{(A1)} holds: $H_A \cap H_B = H_{A \cap B}$ for all $A,B$.
At $\rho = 1$, $X_3 = X_1$ a.s., 
$H_{\{1\}} \cap H_{\{3\}} = H_{\{1\}}$, whereas
$H_{\{1\}\cap\{3\}} = H_\varnothing$. Hence \textnormal{(A1)} fails.
\end{lemma}

\emph{Proof sketch.} Each intersection collapses to the
shared-variable space: a function measurable with respect to two
coordinates of maximal correlation $\rho < 1$ must be a.s.\ constant
(Gebelein's theorem~\cite{gebelein1941,lancaster1957}), and the cases
involving $X_2$ reduce to this one after conditioning on the shared
coordinate, using $X_2 \perp (X_1,X_3)$. At $\rho = 1$ the collapse
$X_3 = X_1$ gives $H_{\{1\}} \cap H_{\{3\}} = H_{\{1\}} \neq
H_\varnothing$, so \textnormal{(A1)} fails. The case-by-case verification and measurability details are in
Appendix~\ref{app:a1}.

\begin{lemma}[Friedrichs-angle table]
\label{lem:angles}
In the probe geometry, the nonzero values of the Friedrichs angle coefficient among the spaces
$H_A$ form a $4$-cycle with common value $\rho$:
\begin{align}
c(H_{\{1\}},H_{\{3\}}) &= c(H_{\{1\}},H_{\{2,3\}})
 = c(H_{\{3\}},H_{\{1,2\}}) \\
 &= c(H_{\{1,2\}},H_{\{2,3\}}) = \rho .
\end{align}
All remaining pairs have angle $0$.
\end{lemma}

\emph{Proof sketch.} Nested pairs, and pairs separated by
$X_2$, have angle $0$. For each remaining pair, expanding in the
normalized Hermite bases and applying Mehler's formula yields a
diagonal cross-Gram operator with norm $\rho$, attained at first
Hermite degree; the full computation is given in
Appendix~\ref{app:angles}.

% Numerical verification: feshchenko_check. All 27 estimable pairs,
% out-of-sample split-half CCA with standard errors, N = 1.5e6:
% rho-edges at 0.3014/0.6001/0.9003 (+/- 0.0012-0.0016); all zeros
% within noise.

\begin{proposition}[Feshchenko spectrum and the A2 threshold]
\label{prop:a2}
In the probe geometry, the Feshchenko matrix over the power set
($2^3 = 8$ subsets) has spectrum
$\{1-2\rho,\, 1, \dots, 1,\, 1+2\rho\}$, the eigenvalue $1$ having
multiplicity six.
Assumption \textnormal{(A2)} holds if and only if $\rho < 1/2$.
\end{proposition}

\emph{Proof sketch.} By Lemma~\ref{lem:angles}, the Feshchenko matrix
is $\Delta = I - \rho\,A$, with $A$ the $4$-cycle adjacency on
$\{1\},\{3\},\{1,2\},\{2,3\}$ with zero rows and columns for the isolated vertices. The $4$-cycle contributes eigenvalues $\{2,0,0,-2\}$, while isolated vertices contribute six
additional eigenvalues $1$, giving 
$\operatorname{spec}(\Delta) = \{1-2\rho, 1, \dots, 1, 1+2\rho\}$ and
$\lambda_{\min} = 1-2\rho$, so \textnormal{(A2)} holds iff
$\rho < 1/2$. See Appendix~\ref{app:a2}.

Assumption \textnormal{(A2)} implies all pairwise Friedrichs angles are
strictly below $1$~\cite[Prop.~4]{idrissi2025}. The probe geometry shows
the converse fails for $d \ge 3$: every angle equals $\rho < 1$, yet
positive definiteness fails at $\rho = 1/2$ (for $d = 2$, \textnormal{(A2)} reduces to ``angle $< 1$'', so the gap cannot appear in two-input examples). It is therefore a concrete distribution in which
\textnormal{(A2)} fails while the top-level order projection remains
well defined (Theorem~\ref{thm:gaussian-order}).
% Artifact: feshchenko_check (a2_status rows: PD at rho=0.3; expected
% failures at rho=0.6, 0.9; lambda_min matches 1-2rho to 3 decimals).

\subsection{Interaction Order Under Gaussian Dependence}

The positive results rest on a sector decomposition induced by the
independent input. Because $X_2 \perp (X_1,X_3)$ and the normalized
Hermite polynomials $\{\hat{he}_k\}_{k\ge0}$ form an orthonormal basis of
$L^2(X_2)$,
\begin{equation}
\label{eq:sectors}
L^2\bigl(\sigma(X)\bigr)
 \;=\; \bigoplus_{k \ge 0} \hat{he}_k(X_2) \otimes L^2(X_1,X_3),
\end{equation}
an orthogonal decomposition into \emph{sectors}. The pair spaces decompose across sectors as follows: $H_{\{1,3\}}$ occupies sector $0$ entirely
(it has no $X_2$ dependence); the sector-$k$ component of $H_{\{1,2\}}$
is $\hat{he}_k(X_2)\cdot\{a(X_1)\}$, and that of $H_{\{2,3\}}$ is
$\hat{he}_k(X_2)\cdot\{b(X_3)\}$.

\begin{theorem}[Order identifiability for all $\rho < 1$]
\label{thm:gaussian-order}
In the probe geometry with $\rho < 1$, the algebraic sums
$H_{\{1\}} + H_{\{2\}} + H_{\{3\}}$ and
$H_{\{1,2\}} + H_{\{1,3\}} + H_{\{2,3\}}$ are closed, so they coincide
with $\mathcal{S}_1$ and $\mathcal{S}_2$. Hence the projections
$P_{\mathcal{S}_1}$ and $P_{\mathcal{S}_2}$ are unique and attained by functions
of the stated forms, and $\operatorname{ord}(h)$,
$F_1(h)$, and $F_2(h)$ are well defined and identified for every
square-integrable $h$. In particular, this remains true for
$\rho \in [1/2, 1)$, where Assumption \textnormal{(A2)} fails
(Proposition~\ref{prop:a2}).
\end{theorem}

\emph{Proof sketch.} It suffices to show that the two algebraic sums are closed, so that the
projections are attained and unique. The
$\mathcal{S}_1$ sum is closed because $H_{\{2\}}^0$ is orthogonal to
$H_{\{1\}}^0 + H_{\{3\}}^0$,itself closed since their Friedrichs angle is $\rho < 1$ (Gebelein's
theorem~\cite{gebelein1941,deutsch2001}). The $\mathcal{S}_2$sum respects the orthogonal sector decomposition~\eqref{eq:sectors}, with each
sector $k \ge 1$ isometric to $\bar{\mathcal{A}}$,
$\mathcal{A} = \{a(X_1)+b(X_3)\}$. Each graded component is closed, but the infinite orthogonal sum
requires an additional uniformity argument: the \emph{same} subspace pair, and hence the same angle $\rho$, appears in every
sector, so the component
maps are bounded uniformly in $k$ (constant $2 + 8/(1-\rho)$), and the
graded pieces reassemble. Appendix~\ref{app:closedness} contains the full
argument on centered representatives; uniqueness of the additive part
is Lemma~\ref{lem:a1}(i).

\begin{theorem}[Exact degradation law]
\label{thm:F}
Let $h = X_1 X_2 X_3$ in the probe geometry. Then
\begin{equation}
  F_2(h) \;=\; \frac{(1-\rho^2)^2}{(1+\rho^2)(1+2\rho^2)} .
\end{equation}
\end{theorem}

\begin{proof}
Since $X_1X_2X_3 = \hat{he}_1(X_2)\cdot g$, where $g = X_1X_3$, the target
occupies sector $1$ alone. By Theorem~\ref{thm:gaussian-order}, the sector-$1$ part of
$\mathcal{S}_2$ is $\hat{he}_1(X_2)\cdot\bar{\mathcal{A}}$, so
$\operatorname{dist}(h,\mathcal{S}_2)^2
 = \operatorname{dist}_{L^2(X_1,X_3)}(g,\bar{\mathcal{A}})^2$.
In particular, $H_{\{1,3\}}$ contributes nothing because it lies entirely in sector $0$.

The best additive approximation $a(X_1) + b(X_3)$ of $g$ is
characterized by the backfitting conditions
$\mathbb{E}[g - a - b \mid X_1] = 0$ and
$\mathbb{E}[g - a - b \mid X_3] = 0$. Writing
$a = \sum_n \alpha_n He_n(X_1)$, $b = \sum_n \beta_n He_n(X_3)$ and
using Mehler's identity
$\mathbb{E}[He_n(X_3) \mid X_1] = \rho^{n} He_n(X_1)$, the equations
decouple by Hermite degree. Since
$\mathbb{E}[g \mid X_1] = \rho X_1^2 = \rho\bigl(He_2(X_1) + 1\bigr)$
(and symmetrically in $X_3$), only the constant and degree $2$ coefficients contribute:
\begin{equation}
\alpha_2 + \rho^2 \beta_2 = \rho, \qquad
\beta_2 + \rho^2 \alpha_2 = \rho
\;\;\Longrightarrow\;\;
\alpha_2 = \beta_2 = \frac{\rho}{1+\rho^2}.
\end{equation}
The system is nonsingular for $\rho < 1$ (determinant $1-\rho^4$),
and the constant equal to $\mathbb{E}[g] = \rho$.

Norms follow from $\mathbb{E}[He_m(X_1)He_n(X_3)] = \delta_{mn}\, n!\,
\rho^{n}$: the centered captured variance is
\begin{equation}
\alpha_2^2\,2! + \beta_2^2\,2! + 2\alpha_2\beta_2\,2!\,\rho^2
 = \frac{4\rho^2}{1+\rho^2},
\end{equation}
while $\operatorname{Var}(g) = \mathbb{E}[g^2] - \rho^2
 = (1 + 2\rho^2) - \rho^2 = 1 + \rho^2$. Hence
\begin{equation}
\operatorname{dist}(g,\bar{\mathcal{A}})^2
 = (1+\rho^2) - \frac{4\rho^2}{1+\rho^2}
 = \frac{(1+\rho^2)^2 - 4\rho^2}{1+\rho^2}
 = \frac{(1-\rho^2)^2}{1+\rho^2}.
\end{equation}
Since $\mathbb{E}[h] = 0$ and
$\operatorname{Var}(h) = \mathbb{E}[X_1^2X_2^2X_3^2] = 1 + 2\rho^2$,
\begin{equation}
F_2(h) = \frac{(1-\rho^2)^2}{(1+\rho^2)(1+2\rho^2)}. \qedhere
\end{equation}
\end{proof}

% Verification artifacts: hermite_verification (semi-analytic machinery
% equals the closed form to 1e-15 at all rho; independent Monte Carlo
% with the explicit optimizer matches at MC noise); order_probe_v2
% (empirical curve within one seed-sd at every rho: 0.9950/0.6461/
% 0.3033/0.0896/0.0078/~0/0 vs 1/0.6438/0.3000/0.0882/0.0076/7e-5/0).

\begin{corollary}[Quadratic vanishing at collapse]
\label{cor:quadratic}
With $\varepsilon = 1-\rho^2$,
$F_2(h) = \varepsilon^2 / \bigl((2-\varepsilon)(3-2\varepsilon)\bigr)
 = \varepsilon^2/6 + O(\varepsilon^3)$ as $\rho \to 1$: the loss of order identifiability is quadratic in the support
deficiency, not linear.
\end{corollary}

\begin{proof}
Substitute $1+\rho^2 = 2-\varepsilon$ and $1+2\rho^2 = 3-2\varepsilon$
in Theorem~\ref{thm:F}.
\end{proof}

\begin{proposition}[Spectrum-indexed family]
\label{prop:family}
In the probe geometry, let $h = f(X_1)f(X_2)f(X_3)$, where
$f \in L^2$ is nonzero and satisfies $\mathbb{E}[f] = 0$; define
$g = f(X_1)f(X_3)$, and let $\hat c_n$ denote the normalized Hermite
coefficients of $\mathbb{E}[g \mid X_1]$. Then $F_2(h)$ is independent of the choice of the $X_2$
factor and equals
\begin{equation}
F_2(h) = \frac{\operatorname{Var}(g)
  - \sum_{n\ge1} \dfrac{2\hat c_n^{\,2}}{1+\rho^{n}}}
 {\mathbb{E}[g^2]} .
\end{equation}
In particular, $F_2(h) = 1$ when $\rho = 0$ and $F_2(h) = 0$ when
$\rho = 1$.
\end{proposition}

\emph{Proof sketch.} The $X_2$ factor contributes the scalar
$\mathbb{E}[f^2]$, which cancels between the residual and
$\operatorname{Var}(h)$, reducing the problem to the two-variable
projection of $g = f(X_1)f(X_3)$. The degree-wise normal equations of
Theorem~\ref{thm:F} then apply verbatim with the Hermite coefficients
$\hat c_n$ of $\mathbb{E}[g \mid X_1]$, yielding the captured variance
$\sum_{n\ge1} 2\hat c_n^{\,2}/(1+\rho^n)$. The endpoint values $F_2 = 1$ at
$\rho = 0$ and $F_2 = 0$ at $\rho = 1$ follow immediately. Appendix~\ref{app:family} contains the full argument.

% Out-of-sample validation of Prop. family: the formula PREDICTS the
% tanh-product curve; measured RBF fractions sit +0.001 to +0.011 ABOVE
% the prediction at every rho -- the required direction for a
% finite-basis upper bound. Artifacts: hermite_verification (predictions
% 0.7806/0.4870/0.2045/0.0257 at rho=0.3/0.5/0.7/0.9), order_probe_v2
% (pinned 0.7827/0.4884/0.2086/0.0266), ridge_check.

\begin{proposition}[Non-identifiability at collapse]
\label{prop:collapse}
At $\rho = 1$, $h = X_1X_2X_3$ coincides on the support with the
two-variable function $X_1^2 X_2$, so $\operatorname{ord}(h) = 2$ and no
observational quantity distinguishes a three-way mechanism from a
two-way one. Equivalently, Assumption \textnormal{(A1)} fails
(Lemma~\ref{lem:a1}).
\end{proposition}

\subsection{Practical Estimation Consequences}
\label{sec:estimation}

We conclude with three practical consequences, each verified in the
reproducibility bundle.

\begin{proposition}[Finite classes give upper bounds]
\label{prop:upperbound}
Let $\mathcal{B} \subseteq \mathcal{S}_2$ be a closed subspace, for example
the span of a finite dictionary of functions of at most two variables.
Then
\begin{equation}
F_2^{\mathcal{B}}(h) :=
\frac{\operatorname{dist}(h,\mathcal{B})^2}{\operatorname{Var}(h)}
\;\ge\; F_2(h).
\end{equation}
\end{proposition}
\begin{proof}
Distance to a subspace is nonincreasing under set inclusion.
\end{proof}

\emph{Population scope.} Proposition~\ref{prop:upperbound} is a population result. Finite-sample estimates of
$F_2^{\mathcal{B}}$ satisfy no analogous inequality: in-sample fits are biased
downward and can undershoot $F_2$, while holdout ratios are noisy
in both directions. Empirically, the population value is identified by cross-basis agreement
rather than one-sided convergence (Table~\ref{tab:law}).
% Artifact: order_probe_v2.

\emph{Basis inadequacy masquerades as higher order.} An insufficiently expressive function class inflates the apparent
irreducible fraction: for the tanh product at $\rho = 1$ the polynomial
projection reports $0.152$ where the true value is $0$ (attained by the
RBF class, $0.0001$). Inflated evidence \emph{for} high interaction
order is thus the signature of an inadequate function class -- the
estimator-side analog of the support condition. The resulting check is a diagnostic argument rather than a theorem. Proposition~\ref{prop:upperbound} shows that any finite class yields an upper bound on the identifiable fraction, so when two sufficiently rich and structurally different families agree on the order, basis inadequacy is an unlikely explanation for the residual high-order structure, and when they disagree, the disagreement locates the inadequacy. Agreement raises confidence in the reported order; it does not certify the population order, and we present it in that light throughout.
% Artifact: order_probe_v2, ridge_check.

\emph{Operating regime near collapse.} By
Corollary~\ref{cor:quadratic}, $F_2 = O(\varepsilon^2)$ as
$\rho = 1$, and the target quantity falls below estimator resolution
well before collapse: at $\rho = 0.99$ the degradation law predicts
$7 \times 10^{-5}$ while the RBF-ridge holdout floor is
$0.006 \pm 0.005$; at $\rho = 0.9$ the exact polynomial projection
still resolves the law ($0.0078 \pm 0.0003$ against $0.0076$) but the
flexible estimator is already near its resolution limit ($0.013 \pm 0.004$). How far the measurable regime extends depends on the sample size, and Section~\ref{sec:exp-floor} measures it at four sample sizes from $2{,}000$ to $60{,}000$. The exact projection resolves the law through $\rho = 0.99$ at every sample size, whereas the flexible estimator, whose floor is higher and noisier, resolves $\rho = 0.9$ for the monomial target only at $n = 60{,}000$ and never resolves $\rho = 0.99$.
Beyond the measurable regime, the law remains usable in the forward direction. Given a
measured correlation, it bounds the third-order structure that could
be identified even in principle, whereas direct estimation of the fraction is dominated by sampling noise. A finite-sample theory of this
threshold is open.
% Numbers: order_probe_v2 (Table 1 rows rho=0.9, 0.99); closed form.

\emph{Growth in the number of variables.} The identifiable fraction of a given interaction depends on the variables it involves and on their dependence. Adding variables that are independent of those three leaves the fraction unchanged, since every new two-variable function is orthogonal to the target; adding variables correlated with them opens further absorption channels, which is what the equicorrelated results of Section~\ref{sec:exp-equicorr} show. What grows with dimension in either case is the number of candidate interactions and the estimation burden of screening them, and the noise-floor results of Section~\ref{sec:exp-floor} concern that burden.

\subsection{Limitations and Open Problems}
\label{sec:open}
This paper does not provide a general solution for arbitrary dependence
structures. Theorem~\ref{thm:gaussian-order} is proven in the probe geometry, and the closed form of Theorem~\ref{thm:F} covers the single correlated pair; the equicorrelated and unequal-correlation cases are studied numerically
(Section~\ref{sec:exp-equicorr}) but their closed forms, and the general
covariance case, remain open. The projection definition of order (Definition~\ref{def:order}) applies to any input law, and for a general covariance the same projection is computed numerically, with the closed form serving as a reference value rather than a bound. Nor does it claim identifiability of the full interaction decomposition
beyond \textnormal{(A2)}: only the top-level order split is proven
there. Nor does it claim recovery of causal mechanisms:
interaction order is a property of the observational distribution, and
a genuinely third-order statistical dependence need not reflect a
third-order causal mechanism. Within these limits, the following questions remain open.

\emph{(O1)} Whether the full orthocanonical decomposition, not only the
top-level split, exists in the probe geometry for
$\rho \in [1/2,1)$, i.e.\ beyond \textnormal{(A2)}. The obstruction is
localized in sector $0$: because $H_{\{1,3\}}$ fills that sector
entirely, the top-level split never has to decompose it, whereas the
full decomposition must further split $L^2(X_1,X_3)$ into
$V_\varnothing \oplus V_{\{1\}} \oplus V_{\{3\}} \oplus V_{\{1,3\}}$
compatibly with the cross-sector components of $H_{\{1,2\}}$ and
$H_{\{2,3\}}$ -- a system of oblique splits whose Gram matrix is
exactly the Feshchenko matrix that loses positive definiteness at
$\rho = 1/2$.

\emph{(O2)} General correlation structure: when all pairs are correlated,
$H_{\{1,3\}}$ is no longer confined to sector $0$ and the sectors
couple; the closed form is open.

\emph{(O3)} The analytic law for targets beyond zero-mean products.

\emph{(O4)} Sharp necessary-and-sufficient replacing
\textnormal{(A2)} at $d \ge 3$; Proposition~\ref{prop:a2} shows the
Feshchenko condition is not necessary.

\emph{(O5)} Extension of Theorem~\ref{thm:gaussian-order} to non-Gaussian and mixed discrete and continuous inputs. Remark~\ref{rem:toplevel}, Fact~\ref{thm:regime1} and conditions \textnormal{(A1)}--\textnormal{(A2)} are stated for general input laws, and Appendix~\ref{app:vdem} provides non-Gaussian evidence on real covariates, but the proofs here rely on Gaussian tools, Mehler's expansion and Gebelein's theorem, and do not transfer as they stand.

% ======================================================================
% Paper A -- Experiments
% All numbers transcribed from the verified artifact suite
% (order_probe_v2, ridge_check, hermite_verification, feshchenko_check);
% each artifact ships results.csv (or per_seed.csv), metadata.json with
% a code hash, and check.txt with machine-checked acceptance tests.
% ======================================================================

\section{Experiments}
\label{sec:experiments}

The experiments verify the closed-form law
(Theorem~\ref{thm:F}), validate the spectrum-indexed family
out-of-sample (Proposition~\ref{prop:family}), demonstrate the
estimation consequences (Section~\ref{sec:estimation}), confirm the
angle table and the A2 threshold
(Lemma~\ref{lem:angles}, Proposition~\ref{prop:a2}), test two deployed interaction
detectors (Section~\ref{sec:exp-detectors}), and probe whether the qualitative law survives beyond the exactly
solved geometry (Section~\ref{sec:exp-equicorr}).
Appendix~\ref{app:vdem} adds demonstrations on two real panels, a social-science panel and a multi-site
air-quality panel, whose measured dependence matches the probe geometry. Most of those analyses graft a target of known order onto the real covariates, because without a known target there is no ground-truth order to check the law against; one analysis regresses an observed outcome of the social-science panel and reports the null it finds. Every experiment uses fixed random seeds, writes its results,
configuration, and code hash to disk, and is accepted or rejected by
machine-checked tests committed alongside the results; all tests pass.

\subsection{Setup}
\label{sec:exp-setup}

Data are generated from the probe geometry: $X_1, X_2, Z$ are
i.i.d.\ standard Gaussian and
\begin{equation}
X_3 = \rho X_1 + \sqrt{1-\rho^2}\,Z,
\qquad \rho \in \{0, 0.3, 0.5, 0.7, 0.9, 0.99, 1\},
\end{equation}
with $n = 60{,}000$ and three seeds per configuration. Three targets are used: the
canonical monomial $h = X_1X_2X_3$; the tanh product
$h = \tanh(X_1)\tanh(X_2)\tanh(X_3)$, a non-polynomial genuinely
three-way target whose zero-mean factors make it purely third-order at
$\rho = 0$ (Proposition~\ref{prop:family}); and an additive-index
control
$h = \sigma(X_1+X_2+X_3)$, which involves all three variables but
carries only a small genuine third-order component, testing whether the
estimators report order rather than variable participation.

Two estimators of the irreducible fraction $F_2$ are compared, both
projecting onto (approximations of) the two-variable space
$\mathcal{S}_2$. The \emph{polynomial projection} uses all monomials of
total degree at most $D$ involving at most two variables; for
polynomial-representable targets it computes the population projection
exactly up to sampling error. The \emph{RBF-ridge estimator} uses a
pairwise radial-basis expansion ($331$ features: linear terms, nine Gaussian bumps per variable, and all cross-pair products), ridge
regression with unpenalized intercept, and a $75/25$ holdout; its
output is a test-residual variance fraction. Both estimators span
subsets of $\mathcal{S}_2$, so both \emph{upper-bound} $F_2$ in population
 (Proposition~\ref{prop:upperbound}); ridge strength is immaterial over two
orders of magnitude.

\subsection{The Closed-Form Law}
\label{sec:exp-law}

\begin{table}[t]
\centering
\caption{Monomial target: closed-form law versus two estimator
families (mean $\pm$ sd over three seeds). Both estimators are
upper bounds; the polynomial projection is exact up to sampling error.}
\label{tab:law}
\small
\begin{tabular}{cccc}
\toprule
$\rho$ & $F_2(\rho)$ (Thm.~\ref{thm:F}) & Polynomial ($D{=}4$) & RBF-ridge \\
\midrule
$0$    & $1.0000$ & $0.9950 \pm 0.0008$ & $1.047 \pm 0.004$ \\
$0.3$  & $0.6438$ & $0.6461 \pm 0.0168$ & $0.673 \pm 0.021$ \\
$0.5$  & $0.3000$ & $0.3033 \pm 0.0120$ & $0.307 \pm 0.014$ \\
$0.7$  & $0.0882$ & $0.0896 \pm 0.0041$ & $0.092 \pm 0.002$ \\
$0.9$  & $0.0076$ & $0.0078 \pm 0.0003$ & $0.013 \pm 0.004$ \\
$0.99$ & $0.0001$ & $0.0001 \pm 0.0000$ & $0.006 \pm 0.005$ \\
$1$    & $0$      & $0.0000 \pm 0.0000$ & $0.006 \pm 0.005$ \\
\bottomrule
\end{tabular}
\end{table}

Table~\ref{tab:law} compares Theorem~\ref{thm:F} with both
estimators on the monomial target. The polynomial projection matches
the law within one seed standard deviation at every $\rho \ge 0.3$ and
reproduces both anchors ($1$ at independence, $0$ at collapse). Two
systematic effects are visible, both predicted. At $\rho = 0$
the in-sample polynomial estimate sits $0.0050$ below the exact value
$1$; this is estimation bias from fitting $\approx 30$ basis
coefficients to a heavy-tailed target (the
degree-$3$ basis, with fewer columns, shows half the deficit). The RBF-ridge holdout estimates slightly exceed the polynomial values throughout, and exceed $1$ at $\rho = 0$; both effects
shrink monotonically with the ridge strength ($1.072 \to 1.047 \to
1.031$ for $\lambda = 1, 10, 100$), identifying them as holdout
variance rather than structure. Three further checks confirm this: the semi-analytic machinery of
Proposition~\ref{prop:family} reproduces the closed form to
$2 \times 10^{-15}$; a Monte Carlo evaluation of the optimal additive approximation ($n = 4 \times 10^6$) matches the law to
$0.0025$ or better; and the two estimator families agree across bases
($0.3033$ versus $0.3074$ at $\rho = 0.5$).

\subsection{Noise Floor and Sample Size}
\label{sec:exp-floor}

\begin{table}[t]
\centering
\caption{Estimator noise floor versus sample size (ten seeds per cell). The floor is the estimate returned at $\rho = 1$, where the truth is $0$; for the exact projection, whose floor is $0$ at every $n$, the seed sd at $\rho = 0.9$ is shown. Resolution is the seed mean over the seed sd of the RBF-ridge estimate; above $2$ counts as resolved.}
\label{tab:floor}
\small
\setlength{\tabcolsep}{3pt}
\begin{tabular}{rcccc}
\toprule
 & Poly sd & \multicolumn{2}{c}{RBF floor at $\rho=1$} & RBF resolution \\
$n$ & at $\rho=0.9$ & monomial & tanh & mono.\ / tanh \\
\midrule
$2{,}000$  & $0.0019$ & $0.052 \pm 0.054$ & $0.0022 \pm 0.0020$ & $0.8$ / $3.7$ \\
$5{,}000$  & $0.0009$ & $0.019 \pm 0.016$ & $0.0009 \pm 0.0007$ & $2.3$ / $7.8$ \\
$20{,}000$ & $0.0005$ & $0.015 \pm 0.016$ & $0.0004 \pm 0.0003$ & $1.9$ / $7.6$ \\
$60{,}000$ & $0.0003$ & $0.003 \pm 0.004$ & $0.0001 \pm 0.0000$ & $3.8$ / $20.1$ \\
\bottomrule
\end{tabular}
\end{table}

The detectable range of Section~\ref{sec:estimation} depends on the amount of data. We therefore repeat
the Table~\ref{tab:law} estimation at four sample sizes from $2{,}000$ to $60{,}000$, with ten seeds per cell, for both genuine three-way targets;
at $n = 60{,}000$ the first three seeds regenerate the data of
Table~\ref{tab:law} exactly, which the acceptance tests confirm.
Table~\ref{tab:floor} reports the floor of each estimator and the resolution
of the flexible one at $\rho = 0.9$, where the law predicts $0.0076$.

The two estimators behave differently. The exact projection has no floor of
its own: its mean tracks the closed form at every sample size (within $0.02$
for all $\rho \ge 0.3$ at $n = 60{,}000$), and its seed standard deviation
at $\rho = 0.9$ falls from $0.0019$ to $0.0003$ between $n = 2{,}000$ and
$60{,}000$, roughly as $n^{-1/2}$, so it resolves the law through
$\rho = 0.99$ at every $n$. Its one sample-size artifact is the downward
bias at independence noted above, which grows as $n$ shrinks ($0.875$ at
$n = 2{,}000$ against $0.994$ at $60{,}000$). The flexible estimator, by
contrast, has a floor that falls with $n$ but irregularly at these seed
counts, from about $0.05$ to $0.003$ on the monomial target, and the floor
is what sets its detectable range: it resolves $\rho = 0.9$ on the monomial
only at $n = 60{,}000$, with $n = 5{,}000$ and $20{,}000$ at the threshold,
and it never resolves $\rho = 0.99$, where the law predicts $7 \times
10^{-5}$. On the tanh product, whose adequate-class residual sits far below
the floor, the same estimator resolves $\rho = 0.9$ from $n = 5{,}000$
upward. A flexible estimator's report of a small irreducible fraction must therefore be read
against its own floor at the sample size in hand.
% Artifact: sample_size_floor (per_seed.csv, ten seeds; acceptance tests in check.txt).

\subsection{Out-of-Sample Prediction of a Non-Polynomial Curve}
\label{sec:exp-tanh}

% Control column mean+-sd verified from order_probe_v2/results.csv
% (re-uploaded 2026-07-02).
\begin{table}[t]
\centering
\caption{Spectrum-indexed prediction (Prop.~\ref{prop:family}) versus
measurement for the $\tanh$-product target and additive-index
control. Estimates lie above the prediction at every $\rho$, consistent
with (though not implied by) the population-level upper-bound
property.}
\label{tab:tanh}
\small
\begin{tabular}{cccc}
\toprule
$\rho$ & Predicted & RBF-ridge measured & Control (RBF) \\
\midrule
$0$    & $1.0000$ & $1.0114 \pm 0.0015$ & $0.0160 \pm 0.0004$ \\
$0.3$  & $0.7806$ & $0.7827 \pm 0.0012$ & $0.0108 \pm 0.0002$ \\
$0.5$  & $0.4870$ & $0.4884 \pm 0.0034$ & $0.0067 \pm 0.0002$ \\
$0.7$  & $0.2045$ & $0.2086 \pm 0.0050$ & $0.0030 \pm 0.0001$ \\
$0.9$  & $0.0257$ & $0.0266 \pm 0.0009$ & $0.0004 \pm 0.0000$ \\
$0.99$ & $0.0003$ & $0.0004 \pm 0.0001$ & $0.0000 \pm 0.0000$ \\
$1$    & $0$      & $0.0001 \pm 0.0000$ & $0.0000 \pm 0.0000$ \\
\bottomrule
\end{tabular}
\end{table}

The sharper test of the theory is prediction rather than fit.
Proposition~\ref{prop:family} takes only the Hermite coefficients of
$\tanh$ and outputs a degradation curve never used in any tuning step. Table~\ref{tab:tanh} shows the measured RBF-ridge
fractions matching the prediction across the entire correlation range,
with every deviation positive ($+0.0001$ to $+0.011$), consistent
with the population upper-bound property of
Proposition~\ref{prop:upperbound}, though not entailed by it: the sign guarantee applies to population projections, not for finite-sample
holdout estimates, as the negative deviation at $\rho = 0$ in
Table~\ref{tab:law} demonstrates. The zero-mean product
anchor ($1.011$ at $\rho = 0$) and complete absorption at collapse are both confirmed. The additive-index control behaves as theory predicts for a target
that involves all three variables without being genuinely three-way. Its measured third-order fraction never exceeds $0.019$ at
any $\rho$, one to three orders of magnitude below the genuine
three-way targets.

\subsection{Basis Inadequacy Masquerades as Higher Order}
\label{sec:exp-basis}

The practical warning of Section~\ref{sec:estimation} is visible
directly in the data. At $\rho = 1$ the $\tanh$ product degenerates to
the two-variable function $\tanh(X_1)^2\tanh(X_2)$, so the true
irreducible fraction is $0$. The RBF class, which represents two-variable $\tanh$-type functions, reports $0.0001$; the polynomial
projection, which cannot represent them at the finite degree used,
reports $0.152$ (both from the $n{=}60{,}000$ run of
Section~\ref{sec:exp-tanh}, at a finer noise floor than the 
detector run of Table~\ref{tab:detectors}) -- and this residual is stable in $D$ ($0.153$ at
$D{=}3$, $0.152$ at $D{=}4$), so increasing polynomial degree alone cannot diagnose it. An analyst equipped only with the polynomial
class would conclude that fifteen percent of the variance is
irreducibly three-way when none of it is; cross-class agreement (Table~\ref{tab:law}) rather than
within-class convergence is the check.

\subsection{Deployed Detectors and Apparent Order}
\label{sec:exp-detectors}

The diagnostic of Section~\ref{sec:estimation} applies directly to the interaction
detectors used in practice, whose reported \emph{order} downstream decisions rely on. We run two deployed detectors on
the probe geometry against the identifiable third-order fraction the
theory supplies, using the $\tanh$ product, whose identifiable content
provably collapses to $0$ as $\rho \to 1$, at $n = 20{,}000$ with three
seeds (EBM two). Table~\ref{tab:detectors} reports the outcome.

\begin{table}[t]
\centering
\caption{Deployed detectors on the $\tanh$ product versus the
identifiable third-order fraction $F_2(\rho)$. RBF and EBM are adequate
order-two classes, returning a holdout residual fraction estimating
$\operatorname{dist}(h,\mathcal{S}_2)^2/\operatorname{Var}(h)$; the
degree-$4$ polynomial is impoverished for this target; NID returns a
\emph{ranking} share (three-way strength over top pairwise strength),
not a variance fraction, so it is not compared to $F_2$ by subtraction.
Means over three seeds (EBM two); per-seed dispersion is in the artifact.}
\label{tab:detectors}
\small
\begin{tabular}{cccccc}
\toprule
$\rho$ & $F_2(\rho)$ & RBF & EBM & poly $D{=}4$ & NID share \\
       & (Thm.~\ref{thm:F}) & (adeq.) & (adeq.) & (impov.) & (rank) \\
\midrule
$0$    & $1.0000$ & $1.038$ & $1.001$ & $0.995$ & $0.714$ \\
$0.3$  & $0.6438$ & $0.804$ & $0.809$ & $0.795$ & $0.704$ \\
$0.5$  & $0.3000$ & $0.500$ & $0.511$ & $0.547$ & $0.716$ \\
$0.7$  & $0.0882$ & $0.208$ & $0.220$ & $0.326$ & $0.691$ \\
$0.9$  & $0.0076$ & $0.026$ & $0.029$ & $0.185$ & $0.697$ \\
$0.99$ & $0.0001$ & $0.001$ & $0.001$ & $0.153$ & $0.733$ \\
$1$    & $0$      & $0.000$ & $0.001$ & $0.151$ & $0.728$ \\
\bottomrule
\end{tabular}
\end{table}

\emph{A purified order-two model tracks the oracle.} An Explainable
Boosting Machine---a purified GA$^2$M~\cite{lou2013,lengerich2020},
order-two by construction---agrees with the RBF oracle to within $0.02$
at every $\rho$, and both fall to $\approx 10^{-3}$ at $\rho = 1$,
correctly reporting the interaction as two-way. Cross-class
\emph{agreement} between adequate classes certifies the collapse is
real rather than a basis artifact.

\emph{A weight-reading detector measures something different.} Neural Interaction Detection
(NID)~\cite{tsang2018}ranks feature subsets by interaction strength read from the trained
network's weights. Its strength for the full
triple holds at $0.69$--$0.73$ of the top pairwise strength across
\emph{every} $\rho$, including $\rho = 0.99$, where the identifiable
third-order fraction is below $10^{-3}$, so NID's reported order is
essentially flat in $\rho$: it tracks weight-space interaction strength rather than identifiable
order, carrying no information about whether that order survives
dependence; the
monomial control behaves identically ($0.59$--$0.68$,
flat in $\rho$). The impoverished polynomial class fails similarly as a variance
fraction, retaining $0.15$--$0.19$ of the variance as
irreducibly three-way at $\rho \ge 0.9$ where the truth is $\approx 0$.
In each case the diagnostic is cross-class \emph{agreement}, not
within-class convergence, and it is directly usable: compare two adequate
function classes; when they concur that the identifiable order has
fallen while a detector still reports it, discount the detector's order
claim. A method whose reported order stays flat in $\rho$ is measuring
something other than identifiable order, not misreading it.

Two remarks bound this reading. First, NID's flatness is structural, and it is not a failure at NID's own task. The weight heuristic reads interaction strength from the trained network and is blind to input covariance by construction, so it cannot be expected to see $\rho$; what it measures is a model-internal quantity, distinct from identifiable order. One might hope to recover the identifiable fraction by decorrelating the inputs first, and we tested this with the same implementation, data and seeds as Table~\ref{tab:detectors}, applying NID to ZCA-whitened and to Cholesky-whitened inputs (the raw column reproduces Table~\ref{tab:detectors} to the digit). Whitening moves the share in the right direction, but only partway and by an amount that depends on the whitening chosen: on the tanh product the share at $\rho = 0.99$ falls from $0.73$ on raw inputs to $0.66$ under ZCA and $0.57$ under Cholesky whitening, and on the monomial from $0.65$ to $0.57$ and $0.32$, while the identifiable fraction is below $10^{-3}$. The reason is that whitening changes the estimand rather than exposing it. In whitened coordinates the monomial becomes a different function of independent inputs, and its three-way variance share is $1/(1+2\rho^2)$ under ZCA but $(1-\rho^2)/(1+2\rho^2)$ under Cholesky whitening, two quantities that differ from each other and from $F_2$. Decorrelation therefore does not turn a weight-reading detector into an estimator of identifiable order; the law names the correction such a detector omits. Second, adequate estimators have holdout noise
floors (RBF and EBM bottom out near $10^{-3}$ on this target, higher on
the monomial), so ``collapse to zero'' means ``collapse to
the estimator floor''; the $\tanh$ product is the clean demonstration
because its adequate-class residual sits well below that floor. Unlike the pure projections, NID and EBM call external libraries and
are stochastic, so their columns are taken from the artifact rather
than reproduced bitwise.
% Artifact: nid_whitened_probe (per_seed.csv; raw column equals nid_ebm_order_probe per seed; whitened columns recorded).

\subsection{Equicorrelated and Unequal-Correlation Geometries}
\label{sec:exp-equicorr}

\begin{table}[t]
\centering
\caption{Equicorrelated geometry ($\operatorname{corr}(X_i,X_j)=\rho$
for all pairs; mean $\pm$ sd over three seeds). The single-pair law is
shown for reference; no closed form is claimed for this geometry.}
\label{tab:equicorr}
\small
\setlength{\tabcolsep}{4pt}
\begin{tabular}{cccc}
\toprule
$\rho$ & Monomial (poly $D{=}4$) & tanh product (RBF) &
Single-pair $F_2(\rho)$ \\
\midrule
$0$    & $0.9940 \pm 0.0013$ & $1.0137 \pm 0.0029$ & $1.0000$ \\
$0.3$  & $0.3234 \pm 0.0025$ & $0.5727 \pm 0.0085$ & $0.6438$ \\
$0.5$  & $0.0672 \pm 0.0007$ & $0.2426 \pm 0.0052$ & $0.3000$ \\
$0.7$  & $0.0082 \pm 0.0001$ & $0.0603 \pm 0.0026$ & $0.0882$ \\
$0.9$  & $0.0002 \pm 0.0000$ & $0.0028 \pm 0.0003$ & $0.0076$ \\
$0.99$ & $0.0000 \pm 0.0000$ & $0.0000 \pm 0.0000$ & $0.0001$ \\
$1$    & $0.0000 \pm 0.0000$ & $0.0000 \pm 0.0000$ & $0$ \\
\bottomrule
\end{tabular}
\end{table}

The exactly solved geometry has a single axis of dependence; the
standard collinear-input geometry has many. To probe whether the
qualitative behavior survives, we repeat the study in the equicorrelated
geometry, $\operatorname{corr}(X_i,X_j) = \rho$ for all pairs
(with $X_i = \sqrt{\rho}\,g + \sqrt{1-\rho}\,z_i$), where no
closed form is claimed: the sector decomposition underlying
Theorem~\ref{thm:F} does not apply, and only two anchors are provable
-- $F_2 = 1$ at $\rho = 0$ (independence) and $F_2 = 0$ at
$\rho = 1$, where every target reduces to a one-variable function
of $g$.

Table~\ref{tab:equicorr} shows the outcome. The qualitative shape
persists: monotone decay from the provable anchor $1$ to $0$, seed-stable throughout, with cross-basis agreement between
the polynomial and RBF estimators as tight as in the single-pair case
(e.g.\ $0.0672$ versus $0.0691$ at $\rho = 0.5$). Quantitatively, three
axes of dependence erode order substantially faster than one: at every
mid-range $\rho$ and on every individual seed, the equicorrelated
fraction lies below the single-pair law at equal pairwise correlation
($0.067$ versus $0.300$ at $\rho = 0.5$). The target dependence of the
decay also persists, with the tanh product again eroding more slowly
than the monomial. 

The study also includes a pairwise control. A pairwise
control $h = \tanh(X_1{+}X_2) + \tanh(X_2{+}X_3) + \tanh(X_1{+}X_3)$
lies in $\mathcal{S}_2$ by construction, so its irreducible fraction is
exactly zero at every $\rho$; the RBF estimator measures at most
$3.2 \times 10^{-5}$ across all $\rho$ and seeds, while the degree-$4$
polynomial residual on the same target grows from $0.018$ to $0.065$
with $\rho$, basis error on tanh sums (Section~\ref{sec:exp-basis}).
% Artifact: equicorr_probe (per_seed.csv verified at seed level).

\begin{table}[t]
\centering
\caption{Unequal-correlation geometry: the covariance moves from the identity ($t=0$) to a matrix with pairwise correlations $(0.30, 0.60, 0.45)$ ($t=1$), the correlations scaling with $t$. Mean $\pm$ sd over three seeds; the single-pair law at the strongest pair, $F_2(0.6t)$, is shown for reference only.}
\label{tab:unequal}
\small
\setlength{\tabcolsep}{4pt}
\begin{tabular}{cccc}
\toprule
$t$ & Monomial (poly $D{=}4$) & tanh product (RBF) & $F_2(0.6t)$ \\
\midrule
$0$    & $0.9945 \pm 0.0017$ & $1.0166 \pm 0.0046$ & $1.0000$ \\
$0.25$ & $0.8258 \pm 0.0154$ & $0.9187 \pm 0.0182$ & $0.8942$ \\
$0.5$  & $0.4830 \pm 0.0150$ & $0.6995 \pm 0.0243$ & $0.6438$ \\
$0.75$ & $0.2121 \pm 0.0078$ & $0.4478 \pm 0.0183$ & $0.3764$ \\
$0.9$  & $0.1134 \pm 0.0043$ & $0.3085 \pm 0.0121$ & $0.2454$ \\
$1$    & $0.0697 \pm 0.0026$ & $0.2260 \pm 0.0083$ & $0.1751$ \\
\bottomrule
\end{tabular}
\end{table}

The equicorrelated geometry is symmetric, so we also test a covariance with three unequal nonzero correlations. Table~\ref{tab:unequal} moves the covariance along the straight path from the identity to a matrix with pairwise correlations $0.30$, $0.60$ and $0.45$, with the same estimators, sample size and seeds as Table~\ref{tab:equicorr}. The qualitative law survives this geometry as well: the monomial fraction falls smoothly and monotonically from $0.9945$ to $0.0697$, seed-stable throughout, the two estimators agree within their seed spread at every step, and the pairwise control stays at zero under the RBF class ($< 10^{-4}$ at every $t$). The decay is again faster than any single pair produces alone: at $t = 1$ the strongest pair, with correlation $0.6$, would leave $0.175$ of the monomial under the single-pair law, whereas the three correlated pairs together leave $0.070$, since each pair opens its own absorption channel. The tanh product erodes more slowly than the monomial here too, as in both other geometries.
% Artifact: unequal_corr_probe (per_seed.csv; anchors acceptance-tested, path values recorded).

\subsection{Angles, Spectrum, and the A2 Threshold}
\label{sec:exp-angles}

\begin{table}[t]
\centering
\caption{Friedrichs-angle verification and the A2 threshold
($n = 1.5 \times 10^6$; out-of-sample split-half canonical
correlations with per-estimate standard errors). ``Edges'' lists the
four predicted-$\rho$ angles; ``zeros'' is the largest magnitude among
the predicted-zero pairs.}
\label{tab:angles}
\small
\setlength{\tabcolsep}{4pt}
\begin{tabular}{cccccc}
\toprule
$\rho$ & Edges (range) & Zeros (max $|c|$) &
$\lambda_{\min}$ & $1-2\rho$ & A2 \\
\midrule
$0.3$ & $0.3013$--$0.3014$ & $0.0054$ & $+0.3972$ & $+0.4$ & holds \\
$0.6$ & $0.6001$--$0.6004$ & $0.0046$ & $-0.2004$ & $-0.2$ & fails \\
$0.9$ & $0.8993$--$0.9003$ & $0.0060$ & $-0.8001$ & $-0.8$ & fails \\
\bottomrule
\end{tabular}
\end{table}

Table~\ref{tab:angles} empirically verifies Lemma~\ref{lem:angles} and
Proposition~\ref{prop:a2}. The four predicted-$\rho$ angles
are recovered within three decimals, all predicted-zero pairs are statistically indistinguishable
from zero, the smallest eigenvalue of the empirical Feshchenko matrix
matches $1 - 2\rho$ to three decimals, and the
positive-definiteness status flips exactly at the predicted threshold,
holding at $\rho = 0.3$ and failing at $0.6$ and
$0.9$, correlation levels at which the interaction order remains identifiable and follows the
closed-form law (Theorem~\ref{thm:gaussian-order}, Table~\ref{tab:law}). One estimation result accompanies the verification: empirical angles computed from degree-$4$ feature
products exhibit standard errors $30$--$60$ times larger than the Gaussian
$n^{-1/2}$ rule predicts, an effect of heavy-tailed feature products; the
reported estimates use degree-$2$ features with fully out-of-sample
split-half canonical correlations, which restores nominal error
levels.

\subsection{Reproducibility}
\label{sec:exp-repro}

Each experiment is a self-contained notebook that writes a results
table, a metadata record containing the configuration and a hash of the
estimator code, and an acceptance-test transcript. Random number
generation is seeded and platform-stable: re-running the suite on a
different machine and NumPy version reproduced all reported values to
three or four decimals (the stochastic, library-dependent EBM and NID
columns of Section~\ref{sec:exp-detectors} excepted). The notebooks, artifacts, transcripts, and a script that recomputes every table cell from the shipped artifacts are available at \url{https://doi.org/10.5281/zenodo.25250426}.

% ======================================================================
% Paper A -- Related Work (positioning draft)
% Four literatures, each with the one-sentence relation to our result.
% Bibliography skeleton at the end; entries marked TODO-VERIFY must be
% checked against the source before submission (bibliography-integrity
% rule: no invented fields).
% ======================================================================

\section{Related Work}
\label{sec:related}

\paragraph{Functional ANOVA under dependence.}
The decomposition of a multivariate function into components of
increasing order originates with Hoeffding and Sobol' for independent
inputs~\cite{sobol1993}. For dependent inputs,
Hooker~\cite{hooker2007} introduced the weighted (generalized)
functional ANOVA to prevent diagnostics from extrapolating into
low-density regions, following Stone's weighted-projection
program~\cite{stone1994}. Chastaing, Gamboa, and
Prieur~\cite{chastaing2012} gave the first existence-and-uniqueness
theorem under boundedness of the joint density relative to products of
marginals, with estimation developed in follow-up
work~\cite{chastaing2015}. Parallel work in uncertainty quantification constructs dependent-input
decompositions and indices~\cite{lirabitz2010,kucherenko2012,rahman2014}, with the accompanying observation that the
decomposition is no longer unique under dependence. 

That line is constructive; our question is complementary: which functionals of the
decomposition remain identifiable where the constructions' conditions
fail. Idrissi et al.~\cite{idrissi2025} recently relaxed these requirements to two
qualitative assumptions -- non-perfect functional dependence and
positive definiteness of a matrix of Friedrichs angles -- via oblique
projections, with an explicit worked analysis for Bernoulli
inputs~\cite{ferrere2025}. Our contribution relative to this line is twofold. First,
we show that its two generations of sufficient conditions both fail on
the canonical Gaussian dependence model: the density condition of
\cite{chastaing2012} fails for any $\rho \neq 0$
(Lemma~\ref{lem:c2fails}), and the Feshchenko condition of
\cite{idrissi2025} fails for $\rho \ge 1/2$ in the minimal three-input
geometry (Proposition~\ref{prop:a2}) -- a concrete example separating that
sufficient condition from the conclusion relevant to interaction
order. Second, we exactly solve the Gaussian case these conditions do not reach: interaction order is identifiable for all $\rho < 1$
(Theorem~\ref{thm:gaussian-order}) with a closed-form degradation law
(Theorem~\ref{thm:F}). This answers, for the minimal geometry, the
Gaussian-structure program that \cite{idrissi2025} identifies as open,
and replaces the worst-case eigenvalue bounds of that framework with an
exact law. 

A complementary response to dependence in this literature
abandons the decomposition altogether and redistributes importance by
game-theoretic value: Owen~\cite{owen2014} connected Sobol' indices to
Shapley value, and Song, Nelson, and Staum~\cite{song2016} developed
Shapley effects precisely because classical variance-based indices
become ambiguous under dependent inputs. That line answers how much
credit each variable receives; it does not ask whether the interaction
\emph{order} is determined by the distribution, which is the question
here. Recent work proves that no feature \emph{ranking} is
simultaneously faithful, stable, and complete under
collinearity~\cite{caraker2026}; that impossibility concerns
first-order attributions of a fitted model, whereas our object is the
interaction order of the distribution itself, for which we obtain an
exact law rather than an impossibility.

\textbf{Maximal correlation and angles between subspaces.}
The analytic engine is classical: Gebelein's theorem that the maximal
correlation of a bivariate Gaussian equals $|\rho|$~\cite{gebelein1941},
its extensions by Lancaster~\cite{lancaster1957} and the axiomatics of
R\'enyi~\cite{renyi1959}, and the Hilbert-space result that the sum of two closed subspaces is closed exactly when their Friedrichs angle is below one~\cite{deutsch2001}. Our contribution here is not these tools but
their assembly: a sector decomposition induced by the independent input
reduces the three-variable order problem to a correlated-pair additive
projection, which Mehler's identity then solves degree by degree.

\textbf{Interaction detection and selection.}
A large literature detects or selects statistical interactions:
hierarchical interaction selection via the lasso~\cite{bien2013},
interaction screening from ensembles and the
$H$-statistic~\cite{friedman2008}, neural interaction detection from
network weights~\cite{tsang2018}, and purified additive-plus-pairwise
(GA$^2$M-type) models~\cite{lou2013,lengerich2020}. These methods
ask \emph{which} interactions are present at an assumed order; the
question addressed here is logically prior: whether the \emph{order}
of interaction is determined by the observational distribution at all.
Our results give that question a representation-independent answer --
order is a property of the projection geometry of $\mathcal{S}_k$ --
together with the exact rate at which dependence erodes it and the
estimation warning of Section~\ref{sec:estimation}, which applies to any
of these methods.

\textbf{Identifiability in flexible models.}
Our question parallels identifiability results in tensor
decompositions~\cite{kruskal1977}, nonlinear ICA~\cite{hyvarinen2019},
and the impossibility of unsupervised
disentanglement~\cite{locatello2019}: in each case representational
capacity coexists with observational equivalence classes, and
identifiability is restored only under structural conditions on the
data distribution. The identifiability of interaction \emph{structure} at a fixed order, which variables modulate a given effect, is a related but distinct problem; the present paper addresses the logically prior question of when the \emph{order} itself is identified.

% ======================================================================
% Bibliography maintained in paperA.bib (verification pass completed
% 2026-07-02; all fields checked against sources). Remaining stubs:
% kruskal1977, hyvarinen2019, locatello2019 -- standard published
% references; verify entries against the original sources before submission.
% ======================================================================

\section{Conclusion}
\label{sec:conclusion}

Interaction order is a property of the data before it is a property of
any model, and this paper characterizes when, and how well, the data
determine it. The question needs strictly
less than full interaction-decomposition theory: a top-level split
suffices. Within the Gaussian dependence family this split is
identifiable throughout the nondegenerate regime, and its quality
follows an exact law -- smooth erosion, quadratic vanishing in the
support deficiency, and collapse only under functional dependence --
that extends in closed form across a spectrum-indexed family of
three-way targets and predicts non-polynomial degradation curves out-of-sample. Both known sufficient conditions for interaction decompositions fail on regimes where this order projection remains well defined.

For practice, the results carry a concrete reading: interaction
discoveries at high order on collinear inputs should be discounted in
proportion to the degradation law, and inflated evidence for high
order under an impoverished function class is an estimation artifact
detectable by cross-class agreement, not by within-class convergence.
The open problems of Section~\ref{sec:open} outline the path from the exactly solved Gaussian case to
order-aware diagnostics for interaction-discovery pipelines.

\begin{acks}
This work was supported in part by funding from the Kellogg Institute for International Studies, the Franco Family Institute for Liberal Arts and the Public Good, and the Lucy Family Institute for Data \& Society at the University of Notre Dame. 

\textbf{Generative AI Disclosure.} Generative AI (Anthropic Claude Fable 5.1) was used to assist with writing code for experiment notebooks and the verification script and to assist with polishing author-written text. The pre-registered acceptance checks and the table verification run on the shipped artifacts without any AI involvement. The authors take full responsibility for all content.
\end{acks}

\bibliographystyle{ACM-Reference-Format}
\balance
\bibliography{paperA}
% paperA.bib to be assembled from the verified entries in
% paperA_related_work.tex; TODO-VERIFY entries must be checked first.

% ======================================================================
% Paper A -- Appendix (deferred proofs + reproducibility)
% Task 2: (i) l2-summability of the graded sum, written on centered
% representatives (also resolves R2's component-maps-modulo-constants
% comment); (ii) measurability details for Lemma \ref{lem:a1}(iii);
% (iii) concrete enumeration of machine-checked acceptance tests.
% ======================================================================

\appendix

\section{Deferred Proofs}
\label{app:proofs}

\subsection{Closedness of the Graded Sum in
Theorem~\ref{thm:gaussian-order}}
\label{app:closedness}

We give the full argument that the algebraic sum
$H_{\{1,2\}} + H_{\{1,3\}} + H_{\{2,3\}}$ is closed, written on centered
representatives, which makes precise the component bound used in the
main text.

\paragraph{Centered components and a uniform bound.}
Write $H_{\{1\}}^0$ and $H_{\{3\}}^0$ for the centered subspaces and
\begin{equation}
\mathcal{A} \;=\; \mathbb{R} \,\oplus\, \mathcal{A}^0,
\qquad
\mathcal{A}^0 \;=\; H_{\{1\}}^0 + H_{\{3\}}^0
\;\subseteq\; L^2(X_1,X_3).
\end{equation}
On $\mathcal{A}^0$ the decomposition is unique: if
$a_0 + b_0 = a_0' + b_0'$ with all four functions centered, then
$a_0 - a_0' = b_0' - b_0 \in H_{\{1\}}^0 \cap H_{\{3\}}^0 = \{0\}$
by Lemma~\ref{lem:a1}(i). The component maps
$\pi_1(a_0+b_0) = a_0$ and $\pi_3(a_0+b_0) = b_0$ are therefore
well defined and linear on $\mathcal{A}^0$, and they are bounded with a
constant depending only on $\rho$: since the Friedrichs angle of the
centered pair equals the maximal correlation
$\rho < 1$~\cite{gebelein1941},
\begin{equation}
\|a_0+b_0\|^2
 \;=\; \|a_0\|^2 + \|b_0\|^2 + 2\langle a_0,b_0\rangle
 \;\ge\; (1-\rho)\bigl(\|a_0\|^2 + \|b_0\|^2\bigr),
\end{equation}
so
\begin{equation}
\label{eq:compbound}
\|a_0\|^2 + \|b_0\|^2 \;\le\; \frac{1}{1-\rho}\,\|a_0+b_0\|^2 .
\end{equation}
Closedness of $\mathcal{A}^0$ (hence of $\mathcal{A}$) is immediate
from~\eqref{eq:compbound}: a Cauchy sequence of sums has Cauchy
components, whose limits lie in the closed subspaces $H_{\{1\}}^0$,
$H_{\{3\}}^0$.

\paragraph{Reassembly across sectors.}
Let $u$ belong to the closure of
$H_{\{1,2\}} + H_{\{1,3\}} + H_{\{2,3\}}$ and let
$u = \sum_{k\ge0} \hat{he}_k(X_2)\, u_k$, $u_k \in L^2(X_1,X_3)$, be its
sector decomposition along~\eqref{eq:sectors}, so that
$\sum_k \|u_k\|^2 = \|u\|^2 < \infty$. Because the sector projections
are orthogonal (hence continuous), the closure of the graded algebraic
sum has sector-$k$ part equal to the closure of the corresponding
graded piece: the full space $L^2(X_1,X_3)$ for $k = 0$, and
$\mathcal{A}$ (closed, by the previous paragraph) for every $k \ge 1$.
Hence $u_0 \in H_{\{1,3\}}$ and, for each $k \ge 1$,
$u_k = c_k + a_k^0 + b_k^0$ with $c_k = \mathbb{E}[u_k]$ and centered
$a_k^0 \in H_{\{1\}}^0$, $b_k^0 \in H_{\{3\}}^0$.

Assign the constants to the first component: set
$a_k = c_k + a_k^0$ and $b_k = b_k^0$. Then, using
$|c_k| \le \|u_k\|$, $\|u_k - c_k\| \le 2\|u_k\|$,
and~\eqref{eq:compbound},
\begin{align}
\|a_k\|^2 + \|b_k\|^2
 &\le 2c_k^2 + 2\bigl(\|a_k^0\|^2 + \|b_k^0\|^2\bigr) \\
 &\le C(\rho)\,\|u_k\|^2,
 \qquad C(\rho) := 2 + \frac{8}{1-\rho}.
\end{align}
The constant $C(\rho)$ is uniform in $k$ because the same
centered pair, hence the same angle $\rho$, appears in every sector.
Consequently $\sum_{k\ge1} \|a_k\|^2 \le C(\rho) \|u\|^2 < \infty$
and likewise for $\{b_k\}$, so
\begin{equation}
f = \sum_{k\ge1} \hat{he}_k(X_2)\, a_k \in H_{\{1,2\}},
\quad
g = \sum_{k\ge1} \hat{he}_k(X_2)\, b_k \in H_{\{2,3\}}
\end{equation}
converge in $L^2$ (their partial sums are Cauchy by orthogonality
across sectors), and
$u = f + u_0 + g \in H_{\{1,2\}} + H_{\{1,3\}} + H_{\{2,3\}}$.
The algebraic sum therefore contains its closure, i.e.\ it is closed.
\qed

\subsection{Proof of Lemma~\ref{lem:a1} (rank collapse)}
\label{app:a1}

\begin{proof}
We verify the nontrivial intersections; the rest follow by symmetry or
nesting.

\emph{(i) $H_{\{1\}} \cap H_{\{3\}} = H_\varnothing$.}
Let $W = a(X_1) = b(X_3)$ a.s.\ with $\operatorname{Var}(W) > 0$. The
centered $\tilde W$ satisfies
$\operatorname{corr}(\tilde W, \tilde W) = 1$, but by Gebelein's
theorem~\cite{gebelein1941,lancaster1957} the maximal correlation of a
bivariate Gaussian pair is $\rho < 1$, a contradiction. Hence $W$ is
a.s.\ constant.

\emph{(ii) $H_{\{1\}} \cap H_{\{2,3\}} = H_\varnothing$.}
As in (i), using that the maximal correlation between the Gaussian
vector pair $X_1$ and $(X_2,X_3)$ equals the top canonical
correlation~\cite{lancaster1957,kolmogorov1960}, which is $\rho < 1$.

\emph{(iii) $H_{\{1,2\}} \cap H_{\{1,3\}} = H_{\{1\}}$.}
Let $W = f(X_1,X_2) = g(X_1,X_3)$ a.s. Since $X_2 \perp (X_1,X_3)$, we
have $X_2 \perp X_3 \mid X_1$. Conditionally on $X_1 = x$, the variable
$W_x = f(x,X_2) = g(x,X_3)$ is measurable with respect to two
independent variables; the maximal correlation between independent
variables is $0$, so by the argument of (i), $W_x$ is a.s.\ constant
for a.e.\ $x$. Hence $W = m(X_1)$ with $m(x) = \mathbb{E}[f(x,X_2)]$.

\emph{(iv) $H_{\{1,2\}} \cap H_{\{2,3\}} = H_{\{2\}}$.}
Condition on $X_2$ (independent of $(X_1,X_3)$); conditionally, the
common variable is a function of $X_1$ and of $X_3$, whose conditional
maximal correlation is again $\rho < 1$; apply (i) conditionally.

\emph{(v) $H_{\{1,3\}} \cap H_{\{2,3\}} = H_{\{3\}}$.}
Condition on $X_3$; then $X_1 \perp X_2$, and (iii)'s argument applies.

At $\rho = 1$, $X_3 = X_1$ a.s., so $H_{\{3\}} = H_{\{1\}}$ and (i)
fails. Measurability details for the conditional-constancy arguments
in (iii)--(v) are given in Appendix~\ref{app:measurability}.
\end{proof}

\subsection{Measurability Details for Lemma~\ref{lem:a1}(iii)}
\label{app:measurability}

Let $W = f(X_1,X_2) = g(X_1,X_3)$ a.s., with $f, g$ jointly measurable and square integrable; all identities are modulo null sets, and the statement proved is the $L^2$ identity $H_{\{1,2\}} \cap H_{\{1,3\}} = H_{\{1\}}$. Since $X_2 \perp (X_1,X_3)$, the conditional law of $(X_2,X_3)$ given $X_1 = x$ is the product $P_{X_2} \otimes P_{X_3 \mid X_1 = x}$, and disintegrating $\mathbb{E}[(f(X_1,X_2) - g(X_1,X_3))^2] = 0$ over $X_1$ shows that for $P_{X_1}$-a.e.\ $x$ the variable $W_x := f(x,X_2) = g(x,\tilde X_3^x)$ a.s., where $\tilde X_3^x \sim P_{X_3 \mid X_1 = x}$ is independent of $X_2$. Taking expectations over $X_2$ gives $g(x,\tilde X_3^x) = \mathbb{E}[f(x,X_2)]$ a.s., so $W_x$ is a.s.\ constant, equal to $m(x) := \int f(x,t)\, P_{X_2}(dt)$, which is measurable in $x$ by Fubini's theorem ($f(x,\cdot) \in L^2(P_{X_2})$ for a.e.\ $x$ since $f \in L^2$ of the joint law). The set $\{(x,\omega) : f(x, X_2(\omega)) \neq m(x)\}$ has $P_{X_2}$-null sections for a.e.\ $x$, hence is null for the product law, which is the joint law of $(X_1,X_2)$ since $X_2 \perp X_1$. Therefore $W = m(X_1)$ a.s., i.e.\ $W \in H_{\{1\}}$; the reverse inclusion is trivial. \qed

Parts (iv) and (v) of Lemma~\ref{lem:a1} follow the same scheme with the roles of the conditioning variable and the conditionally independent pair permuted; in (iv) the constancy step uses the conditional maximal correlation $\rho < 1$ (Lemma~\ref{lem:a1}(i) under the conditional law, which is again bivariate Gaussian with correlation $\rho$) instead of independence.

\subsection{Friedrichs-Angle Table (Lemma~\ref{lem:angles})}
\label{app:angles}

\begin{proof}
Nested pairs (including all pairs involving $H_\varnothing$ or
$H_{\{1,2,3\}}$) have angle $0$ by definition. Pairs made independent by
$X_2$ ($\{1\}$--$\{2\}$, $\{2\}$--$\{3\}$, $\{2\}$--$\{1,3\}$) have
maximal correlation $0$.

\emph{$c(H_{\{1\}},H_{\{3\}}) = \rho$.} In the normalized Hermite
bases of the centered spaces, $\{\hat{he}_m(X_1)\}$ and
$\{\hat{he}_n(X_3)\}$ with $m, n \ge 1$, Mehler's expansion gives
$\mathbb{E}[\hat{he}_m(X_1)\hat{he}_n(X_3)] = \delta_{mn}\rho^{n}$:
the cross-Gram operator is diagonal with norm $\rho$, attained at
$m = n = 1$.

\emph{$c(H_{\{1\}},H_{\{2,3\}}) = \rho$} (and symmetrically
$c(H_{\{3\}},H_{\{1,2\}})$). For centered $u(X_1)$,
$\mathbb{E}[u \mid X_2,X_3] = \mathbb{E}[u \mid X_3]$ because
$X_2 \perp (X_1,X_3)$; the angle thus reduces to the previous case.
Equivalently, the maximal correlation between the Gaussian vectors
$X_1$ and $(X_2,X_3)$ is their top canonical correlation
$\rho$~\cite{lancaster1957,kolmogorov1960}.

\emph{$c(H_{\{1,2\}},H_{\{2,3\}}) = \rho$.} The intersection is
$H_{\{2\}}$ (Lemma~\ref{lem:a1}(iv)). Orthonormal bases of the
complements are
\begin{equation}
\{\hat{he}_m(X_1)\hat{he}_k(X_2)\}_{m\ge1,\,k\ge0}
\quad\text{and}\quad
\{\hat{he}_j(X_2)\hat{he}_n(X_3)\}_{j\ge0,\,n\ge1}:
\end{equation}
the conditional
centering $\mathbb{E}[\,\cdot\mid X_2] = 0$ selects exactly $m \ge 1$
(resp.\ $n \ge 1$) since $\mathbb{E}[\hat{he}_m(X_1)] = 0$ for
$m \ge 1$. Independence of $X_2$ from $(X_1,X_3)$ factorizes the cross
moments:
\begin{equation}
\mathbb{E}\bigl[\hat{he}_m(X_1)\hat{he}_k(X_2)\,
            \hat{he}_j(X_2)\hat{he}_n(X_3)\bigr]
 = \delta_{kj}\,\delta_{mn}\,\rho^{n}.
\end{equation}
The cross-Gram operator is diagonal with norm $\rho$.

\emph{$c(H_{\{1,2\}},H_{\{1,3\}}) = 0$.} The intersection is
$H_{\{1\}}$. For $u$ with $\mathbb{E}[u \mid X_1] = 0$ and $v$ with
$\mathbb{E}[v \mid X_1] = 0$, conditional independence
$X_2 \perp X_3 \mid X_1$ gives
$\mathbb{E}[uv] = \mathbb{E}\bigl[\mathbb{E}[u \mid X_1]\,
\mathbb{E}[v \mid X_1]\bigr] = 0$.

\emph{$c(H_{\{1,3\}},H_{\{2,3\}}) = 0$.} Identical, conditioning on
$X_3$ and using $X_1 \perp X_2 \mid X_3$.
\end{proof}

\subsection{Feshchenko Spectrum and the A2 Threshold (Proposition~\ref{prop:a2})}
\label{app:a2}

\begin{proof}
By Lemma~\ref{lem:angles}, $\Delta = I - \rho\,A$, where $A$ is the
adjacency matrix of the $4$-cycle on the vertices
$\{1\},\{3\},\{1,2\},\{2,3\}$ (in cyclic order
$\{1\}\!-\!\{3\}\!-\!\{1,2\}\!-\!\{2,3\}\!-\!\{1\}$), extended by zeros
to the isolated vertices $\varnothing, \{2\}, \{1,3\}, \{1,2,3\}$. The
eigenvalues of the $4$-cycle adjacency are $2\cos(2\pi k/4) \in
\{2,0,0,-2\}$; the isolated vertices contribute eigenvalue $1$ each.
Hence $\operatorname{spec}(\Delta) = \{1-2\rho, 1,\dots,1, 1+2\rho\}$
and $\lambda_{\min} = 1 - 2\rho$.
\end{proof}

\subsection{The Spectrum-Indexed Family (Proposition~\ref{prop:family})}
\label{app:family}

\begin{proof}
Expanding $f(X_2) = \sum_{k} t_k \hat{he}_k(X_2)$ with $t_0 =
\mathbb{E}[f] = 0$, the target decomposes over sectors as
$h = \sum_{k\ge1} t_k\, \hat{he}_k(X_2)\, g$. Each sector-$k$ part of
$\mathcal{S}_2$ is $\hat{he}_k(X_2)\cdot\bar{\mathcal{A}}$, so with
$r = g - P_{\bar{\mathcal{A}}}\,g$ the residual is
$\sum_{k\ge1} t_k\,\hat{he}_k(X_2)\, r$, with squared norm
$\bigl(\sum_{k\ge1} t_k^2\bigr) \|r\|^2 = \mathbb{E}[f^2]\,\|r\|^2$,
while
$\operatorname{Var}(h) = \mathbb{E}[f^2]\,\mathbb{E}[g^2]$
(using $\mathbb{E}[h] = \mathbb{E}[f]\,\mathbb{E}[g] = 0$). The factor
$\mathbb{E}[f^2]$ cancels.

For the projection, the per-degree systems of Theorem~\ref{thm:F}
generalize verbatim: with $\hat c_n$ the coefficients of
$\mathbb{E}[g \mid X_1]$ (equal, by symmetry of $g$, to those of
$\mathbb{E}[g \mid X_3]$), the solution is
$\hat\alpha_n = \hat\beta_n = \hat c_n/(1+\rho^n)$, and the centered
captured variance is
$\sum_{n\ge1}\bigl(\hat\alpha_n^2 + \hat\beta_n^2
 + 2\rho^n \hat\alpha_n\hat\beta_n\bigr)
 = \sum_{n\ge1} 2\hat c_n^{\,2}/(1+\rho^n)$.

At $\rho = 0$ the factors are independent and zero-mean, so for any
pair function $v(X_a,X_b)$, $\mathbb{E}[h\,v] =
\mathbb{E}[f(X_c)]\,\mathbb{E}[\cdot] = 0$ ($c$ the omitted index):
$h \perp \mathcal{S}_2$ and $F_2 = 1$. At $\rho = 1$,
$h = f(X_1)^2 f(X_2) \in H_{\{1,2\}} \subseteq \mathcal{S}_2$, so
$F_2 = 0$.
\end{proof}

\section{Demonstrations on Real Data}
\label{app:vdem}

We close with a demonstration on two real covariate sets. The first is a
country-year panel of political-institutional indicators derived from the
V-Dem database~\cite{vdem}; the second is a multi-site panel of
meteorological and air-quality measurements from Beijing~\cite{zhang2017}.
The two are drawn from deliberately different domains, a social-science
panel with strong, block-structured cross-correlation and a
physical-science panel with smoother, physically constrained
dependence, so that the theory is exercised on two kinds of real dependence structure, neither of them Gaussian.

These are controlled demonstrations, not discovery claims. The true
interaction order behind a real outcome is never known, so we graft targets of \emph{known}
order onto the real covariates, fixing the ground truth by
construction while the empirical correlation structure, non-Gaussian
and unequal across pairs, supplies the dependence. Two patterns recur across both panels: the
qualitative prediction of $F_2(\rho)$ holds, and real dependence at a matched
Pearson correlation absorbs \emph{less} third-order structure than the
Gaussian reference predicts, so more identifiable order survives off-model
than the Gaussian law would suggest (Table~\ref{tab:vdem}). Where we instead regress an observed V-Dem outcome
rather than a grafted target, we detect no identifiable three-way structure
and report that null directly: the demonstrations show that the machinery
behaves correctly on real covariance, not that it manufactures an interaction
the data do not support.

Three things can still be said without a known target.First, the law supplies a reference value: for the estimated covariance, the projection computation gives the fraction of a putative three-way interaction that would remain visible under Gaussian dependence. The V-Dem panel below shows that this is a reference point rather than a bound, since real dependence absorbed less than the Gaussian law predicts by a factor of $2.8$ to $3.8$, and the fraction is target-dependent. Second, cross-class agreement is usable without ground truth, with the logic of Section~\ref{sec:estimation}: if two structurally different families disagree, the disagreement is itself the finding. Third, the sign of a finding is informative on its own: detectors reporting high-order interactions that vanish under a sufficiently rich lower-order class are evidence of dependence-induced absorption, a substantive statement about the data, and the real-outcome analysis below is a null that survives both conditions.

\subsection{First Panel: V-Dem}

The panel of political-institutional indicators was derived from the V-Dem
dataset~\cite{vdem} ($140$ countries;$n = 8{,}000$ complete cases for
the covariate triple, $7{,}944$ with the outcome). The triple --
a nonviolent-campaign count (\texttt{navco\_nonviol}), a civil-society
participation index (\texttt{v2csprtcpt}), and a public-administration
impartiality index (\texttt{v2clrspct}) -- matches the probe geometry of the main text: one strongly
correlated pair (Pearson $0.597$) and a third variable nearly
independent of both ($-0.03$, $-0.10$). The first variable is a sparse
count (kurtosis $\approx 34$).

\textbf{Semi-synthetic targets on real dependence.}
Known-order targets are grafted onto the real covariates: the centered
monomial and centered tanh product (genuinely third-order under
independence) and the pairwise control
$\tanh(X_1{+}X_2)+\tanh(X_2{+}X_3)+\tanh(X_1{+}X_3)$, whose population
fraction is zero by construction. Three conditions are compared:
standardized real data, rank- Gaussianized data, and
column-permuted data (dependence destroyed, marginals kept). The transforms define the estimand and are fitted on the full sample; splits are random.
Table~\ref{tab:vdem} reports three estimators per cell.

\begin{table}[t]
\centering
\caption{Semi-synthetic order fractions on the V-Dem (upper) and Beijing (lower) triples; mean $\pm$ sd over three seeds.}
\label{tab:vdem}
\small
\setlength{\tabcolsep}{3pt}
\begin{tabular}{llccc}
\toprule
Condition & Target & Poly (in) & Poly (OOS) & RBF \\
\midrule
\multicolumn{5}{l}{\emph{V-Dem}} \\
real & monomial & $0.4634$ & $0.604 \pm 0.055$ & $0.432 \pm 0.061$ \\
real & tanh prod. & $0.5037$ & $0.643 \pm 0.057$ & $0.476 \pm 0.073$ \\
real & pairw.\ ctrl. & $0.0046$ & $0.0047$ & $0.0000$ \\
Gauss. & monomial & $0.4976$ & $0.668 \pm 0.058$ & $0.417 \pm 0.076$ \\
Gauss. & tanh prod. & $0.5584$ & $0.733 \pm 0.074$ & $0.470 \pm 0.098$ \\
Gauss. & pairw.\ ctrl. & $0.0110$ & $0.0119$ & $0.0000$ \\
permuted & monomial & $0.905 \pm 0.040$ & $1.472 \pm 0.404$ & $1.346 \pm 0.258$ \\
permuted & tanh prod. & $0.954 \pm 0.017$ & $1.180 \pm 0.162$ & $1.214 \pm 0.165$ \\
permuted & pairw.\ ctrl. & $0.0105$ & $0.0109$ & $0.0000$ \\
\midrule
\multicolumn{5}{l}{\emph{Beijing}} \\
real & monomial & $0.0204$ & $0.021 \pm 0.001$ & $0.020 \pm 0.002$ \\
real & tanh prod. & $0.1039$ & $0.110 \pm 0.007$ & $0.042 \pm 0.003$ \\
real & pairw.\ ctrl. & $0.0088$ & $0.0091$ & $0.0000$ \\
Gauss. & monomial & $0.0278$ & $0.028 \pm 0.002$ & $0.026 \pm 0.002$ \\
Gauss. & tanh prod. & $0.1586$ & $0.157 \pm 0.002$ & $0.031 \pm 0.001$ \\
Gauss. & pairw.\ ctrl. & $0.0160$ & $0.0160$ & $0.0000$ \\
permuted & monomial & $0.993 \pm 0.004$ & $1.012 \pm 0.008$ & $1.034 \pm 0.006$ \\
permuted & tanh prod. & $0.998 \pm 0.001$ & $1.003 \pm 0.001$ & $1.011 \pm 0.002$ \\
permuted & pairw.\ ctrl. & $0.0178$ & $0.0182$ & $0.0000$ \\
\bottomrule
\end{tabular}
\end{table}

Three observations. First, on the Gaussianized real dependence -- whose
measured structure matches the probe geometry -- the irreducible
fraction ($0.498$ in-sample; $0.668 \pm 0.058$ out of sample) sits far
\emph{above} the Gaussian-copula single-pair reference
$F_2(0.597) = 0.178$: real dependence at equal Pearson
correlation is substantially \emph{less} absorbing than Gaussian
dependence, so the law is a reference point, not a bound. Second, the permuted condition exhibits the
operating-regime phenomenon of Section~\ref{sec:estimation} on real
marginals at $\rho = 0$: the provable population value is exactly $1$,
and the two polynomial estimators bracket it from below ($0.905 \pm 0.040$ in-sample) and above ($1.472 \pm 0.404$ out of sample) without resolving it, because
the sparse-count marginal pushes product targets outside
estimator resolution at $n = 8{,}000$. Third, the pairwise control measures at most
$2 \times 10^{-5}$ under the RBF class in every condition, consistent with its provable population value of
zero.

\textbf{Real outcome.}
We regress an institutional-change
outcome (\texttt{upturn}; kurtosis $\approx 75$) on the triple with
country-blocked $75/25$ holdouts over five split seeds, all transforms
fitted on training countries only. The at-most-two-variable classes
explain little ($R^2 \approx 0.02$ on standardized data), and the
three-way gap is a null under both conditions
($+0.0001 \pm 0.0033$ and $+0.0009 \pm 0.0029$), consistent
with the pre-registered expectation.
% Artifact: vdem_order_demo (per_seed.csv verified at seed level).

\subsection{Second Panel: Multi-Site Air Quality}
The same design is repeated on the Beijing multi-site air-quality
panel~\cite{zhang2017} ($12$ sites, hourly records, $420{,}768$ pooled complete cases; one $60{,}000$-row
subsample per seed). The triple -- temperature,
pressure, and wind speed -- again mirrors the probe geometry, now with
a \emph{negative} strong pair ($\operatorname{corr}(\mathrm{TEMP},
\mathrm{PRES}) = -0.832$; third variable at $+0.03$, $+0.06$); since
the law is even in $\rho$, the single-pair reference applies unchanged
at $|\rho|$, giving $F_2(0.832) = 0.0236$, deep in the absorbing
regime. All three marginals here are benign (kurtosis about $2$, $2$, $7$), and
the permuted product anchors pass on every seed (Table~\ref{tab:vdem}). The lower panel of Table~\ref{tab:vdem} completes the picture, and the copula
observation lands on the \emph{other} side of the reference here: the
measured monomial fraction is $0.0205 \pm 0.0011$ on the standardized
real data (about $13\%$ below the reference $0.0236$) and
$0.0281 \pm 0.0017$ on the Gaussianized data (about $19\%$ above),
against the factor of $2.8$ to $3.8$ on
the social-science panel. The temperature--pressure pair is close to jointly Gaussian, so the two panels replace a single-dataset caveat with a characterization: the law is accurate when its Gaussian premise approximately holds, and errs in the less-absorbing direction, as a reference point rather than a bound, when the dependence is strongly non-Gaussian; the pairwise control stays below $3.8 \times 10^{-5}$ throughout.
% Artifact: beijing_order_demo (per_seed.csv verified at seed level).

\end{document}